\documentclass{article}
\usepackage[dblblindworkshop, final]{neurips_2026}
\workshoptitle{Interpretability for Discovery}
\usepackage[utf8]{inputenc} 
\usepackage[T1]{fontenc}    
\usepackage{hyperref}       
\usepackage{url}            
\usepackage{booktabs}       
\usepackage{amsfonts}       
\usepackage{nicefrac}       
\usepackage{microtype}      
\usepackage{xcolor}         
\usepackage{graphicx}
\usepackage{amssymb}
\usepackage{pifont}
\newcommand{\cmark}{\ding{51}}%
\newcommand{\xmark}{\ding{55}}%
\usepackage{amsmath}
\usepackage{caption}
\usepackage{booktabs}
\usepackage{graphicx}
\usepackage{booktabs}
\usepackage{diagbox}

\title{Sparse Autoencoder Features Causally Influence Active-Site Token Predictions}

\author{%
  Amartya Hatua\\
  AI Center of Excellence\\
  Fidelity Investments\\
  Boston, MA, USA \\
  \texttt{amartyahatua@gmail.com} \\
  \And
  Ashley Nicole Babjac \\
  Institute of Food Science and Biotechnology\\
  Universität für Bodenkultur Wien \\
  Vienna, Austria \\
  \texttt{ababjac@gmail.com} \\
  \AND
  Adrienne Hoarfrost \\
  University of Georgia\\
  Athens, GA, USA \\
  \texttt{adrienne.hoarfrost@uga.edu} \\
}

\begin{document}

\maketitle

\begin{abstract}

Protein language models (PLMs) encode rich functional information, yet how this information is organized internally and whether specific features causally drive predictions remain unclear. We study enzyme-function representations in ESM-2 using layer-wise probing, sparse autoencoders (SAEs), and causal intervention. Functional information peaks at an intermediate layer rather than the final layer, suggesting that layer selection matters for downstream function prediction. A TopK SAE trained on this layer recovers EC-specific features that strongly localize to annotated active sites, with active-site residues ranking in the top 5\% of feature activations in 97.1\% of cases. Ablating these features selectively degrades active-site predictions, whereas matched random controls show no comparable effect. These results identify both where functional information is most accessible in ESM-2 and which sparse features are causally involved in its predictions.

\end{abstract}

\section{Introduction}



Interpretability in protein models has largely focused on attribution or alignment with biological annotations such as active sites and conserved motifs \citep{vig2020bertology, rao2020transformer}. Protein language models (PLMs), including ESM-2, encode substantial structural and functional information \citep{unsal2022learning, outeiral2024codon}, but how this information is represented internally and whether it causally influences predictions remain unclear.

We address this by combining layer-wise analysis, sparse autoencoders (SAEs), and causal intervention. Using enzyme function as a testbed, we identify the ESM-2 layer where functional information is most accessible, train an SAE on its representations, and identify EC-discriminative features that localize to annotated active sites. We then ablate these features during ESM-2's forward pass and measure changes in masked-token predictions.

We find that functional information peaks at an intermediate layer, SAE features align with EC function and catalytic residues, and their ablation selectively disrupts active-site predictions. These results show that the identified sparse features are not merely correlated with biological function but are causally involved in ESM-2's computation.

\section{Layer Selection via Linear Probing}
 
For this study, we employ the ESM-2 protein language model (\texttt{facebook/esm2\_t6\_8M\_UR50D}) \citep{lin2023evolutionary} and identify the optimal ESM-2 layer via linear probing
\citep{alain2016understanding}. For each of the seven layers and each of the four EC hierarchy levels, we train an independent logistic regression classifier on frozen, mean-pooled representations,
keeping only classes with $\geq 2$ training examples and using a
stratified 80/20 split. 

  
\subsection{Results}
 
\begin{figure}[htbp]
    \centering
    \begin{minipage}{0.45\textwidth}
        \centering
        \captionof{table}{Linear probe accuracy (\%) on frozen ESM-2 (8M) representations at each
layer)}
\label{tab:layer_probe}
        \begin{tabular}{ccccc}
            \toprule
\textbf{Layer} & \textbf{EC L1} & \textbf{EC L2} & \textbf{EC L3} & \textbf{EC L4} \\
               & \small{(7)} & \small{(~70)} & \small{(~230)} & \small{(4,068)} \\
\midrule
0 & 41.4 & 19.4 & 17.7 & 16.5 \\
1 & 63.4 & 62.8 & 70.1 & 82.7 \\
2 & 69.5 & 74.1 & 81.4 & 90.3 \\
3 & 80.0 & 84.3 & 88.9 & 93.4 \\
4 & 85.1 & 90.2 & 93.4 & 96.4 \\
\textbf{5} & \textbf{86.9} & \textbf{92.2} & \textbf{95.3} & \textbf{97.7} \\
6 & 84.7 & 87.3 & 89.9 & 92.1 \\
\bottomrule
\end{tabular}
\end{minipage}
    \hfill
    \begin{minipage}{0.45\textwidth}
        \centering
        \includegraphics[width=\linewidth]{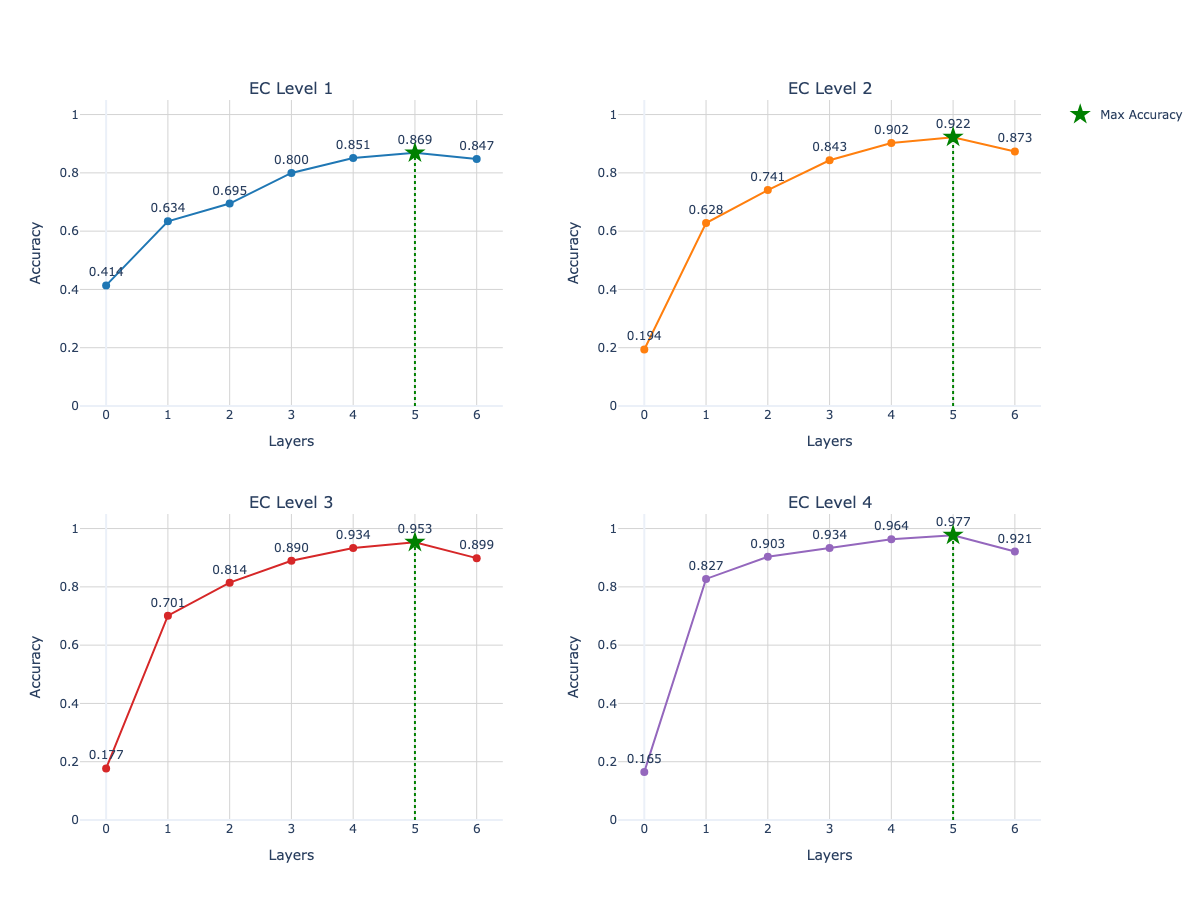}
        \captionof{figure}{Linear probe accuracy (\%) curves}
        \label{fig:linear_probe}
    \end{minipage}
\end{figure}

Table~\ref{tab:layer_probe} reports linear probe accuracy across all seven layers
and four EC hierarchy levels. Layer 5 achieves the highest accuracy at every EC
level and is selected as the representation layer for all subsequent analyses.
 


\textbf{Layer 5 is optimal:}
Probe accuracy at EC Level 4 peaks at Layer 5 with 97.7\%, substantially
exceeding all other layers. The final layer over-specializes for the pretraining objective \citep{tenney2019bert} - masked language modeling in ESM-2's case - which degrades the linear separability of intermediate functional representations.

 \textbf{Representation geometry analysis:}
To provide mechanistic support for the EC hierarchy inversion, we measure
the geometric structure of Layer 5 representations via pairwise cosine
similarity between proteins sharing an EC class versus proteins from
different classes. We sample 50{,}000 within-class pairs at each EC level
and 50{,}000 between-class pairs as baseline.

\begin{table}[h]
\centering
\caption{Pairwise cosine similarity of ESM-2 Layer 5 mean-pooled
         representations (148{,}626 training proteins)}
\label{tab:pairwise_geometry}
\begin{tabular}{lccc}
\toprule
\textbf{Condition} &
\textbf{Mean $\pm$ Std} &
\textbf{N pairs} &
\textbf{Separability} \\
\midrule
EC Level 1 within-class   & $0.937 \pm 0.041$ & 50{,}000 & $1.024\times$ \\
EC Level 4 within-class   & $0.989 \pm 0.022$ & 50{,}000 & $1.081\times$ \\
Between-class (baseline)  & $0.915 \pm 0.048$ & 50{,}000 & $1.000\times$ \\
\midrule
\multicolumn{4}{l}{Welch's $t$-test (L4 vs L1 within-class):
    $t = 249.78$,\; $p \approx 0$} \\
\bottomrule
\end{tabular}
\end{table}

EC Level 4 within-class similarity ($0.989 \pm 0.022$) significantly
exceeds EC Level 1 ($0.937 \pm 0.041$; $t = 249.78$, $p \approx 0$). The
between-class baseline stays at $0.915 \pm 0.048$, so the gap reflects
genuine within-class clustering rather than a global density shift.
Separability is $1.081\times$ at Level 4 versus $1.024\times$ at Level 1:
specific enzyme classes form tighter geometric clusters in Layer 5 than
broad reaction categories. This explains the hierarchy inversion in Table~\ref{tab:layer_probe}. Level 4
classes occupy distinct neighborhoods a linear probe can exploit to reach
97.7\% accuracy; Level 1 categories sit barely above the between-class
background ($1.024\times$), providing almost no linearly separable signal
despite having far fewer target classes (86.9\%).

\subsection{Sparse Autoencoder}
We train a TopK SAE on per-residue Layer~5 representations, expanding the 320-dimensional space into a sparse, overcomplete basis. TopK retains only the $K$ largest post-ReLU activations, enforcing exact $K$-sparsity. We train on 41.6M residues and evaluate 20 combinations of $D\in{4096,8192,16384,32768,65536}$ and $K\in{64,128,256,512}$. Based on reconstruction quality and sparsity, we select $D=65{,}536$ ($204\times$ expansion) and $K=128$ ($\text{Cos}=0.9908$, $\text{MSE}=0.115$; Appendix~\ref{app:sae_training}), yielding 1,865 discriminative features across 131 EC classes for causal analysis.

\section{Feature Taxonomy}
\label{sec:taxonomy}

We next classify the $65{,}536$ learned features by their activation behaviour across EC classes. For each SAE feature ($f$) and each EC Level 4 class ($c$), we compute two metrics over the training dataset:

\textbf{Specificity:} The fraction of residues activating feature
      $f$ (activation $> 0$) that belong to EC class $c$, where $r$ indexes
      %
      \begin{equation}
          \text{Spec}(f, c) =
          \frac{|\{r : z_f(r) > 0 \;\wedge\; \text{EC}(r) = c\}|}
               {|\{r : z_f(r) > 0\}|}
      \end{equation}
        
\textbf{Evidence:} Total number of residues activating
      feature $f$ for class $c$:
      \begin{equation}
          \text{Evid}(f, c) =
          |\{r : z_f(r) > 0 \;\wedge\; \text{EC}(r) = c\}|
      \end{equation}

A feature $f$ is labelled \textbf{discriminative} for EC class $c$ if it satisfies both criteria simultaneously:
\begin{equation}
    \text{Spec}(f, c) \geq 0.90 \quad \text{and} \quad
    \text{Evid}(f, c) \geq 100
\end{equation}

Of 65{,}536 features, 1{,}865 are discriminative across 131 EC Level 4 classes, including 51 classes with $\geq 5$ features, with mean specificity 0.946 and evidence from 2{,}669 residues. The rest are general, mixed, or dead; the 63.6\% dead rate mainly reflects limited data for rare EC classes.

\section{Active Site Localization Analysis}
\label{sec:bio_validation}

In this section, we test whether discriminative features preferentially activate at annotated active sites rather than arbitrary residues, providing functional evidence before the causal interventions in Section~6. All annotations come from UniProt Swiss-Prot \citep{UniProt}, using only \texttt{active\_site} labels.

\subsection{Analysis 1: Broad Enrichment at Functional Positions}
\label{sec:enrichment}

For each protein with at least one UniProt active site annotation and at least
one EC-matched discriminative feature, we compute an \textit{enrichment score}:
\begin{equation}
    \text{Enrichment} =
    \frac{\text{mean activation at annotated active site positions}}
         {\text{mean activation at all other positions}}
\end{equation}
An enrichment score above 1 indicates that EC-matched discriminative features
activate more strongly at functional positions than at background positions
within the same protein. Across 49,995 proteins with UniProt active-site annotations and at least one EC-matched discriminative feature, 13,159 (26.3\%) had enrichment $>1$. For example, in a 100-residue protein with active sites at positions 12, 45, and 67, EC-matched features had mean activation 0.817 at active sites versus 0.025 at the other 97 residues, giving $32.7\times$ enrichment. This protein-level metric is conservative because it averages all EC-matched features, including subfamily-specific features that activate only for subsets of an EC class. We therefore use the per-feature ranking analysis below as a more sensitive localization test.

\subsection{Analysis 2: Active Site Ranking}
For each protein-feature pair with matching EC Level 4 labels, we rank all residues by feature activation (rank 1 = highest) and record the ranks of annotated active-site residues. Active-site residues ranked in the top 5\% for 97.1\% of protein-feature pairs and top 10\% for 99.1\%. The 6.7\% exact-hit rate suggests features capture active-site neighborhoods rather than individual residue identities.

\begin{table}[h]
\centering
\caption{Active site ranking across 170,000+ EC-matched protein-feature pairs spanning 37 EC classes. Active site ranking results across all EC-matched protein-feature pairs.}
\label{tab:active_site_ranking}
\begin{tabular}{lc}
\toprule
\textbf{Criterion} & \textbf{Rate} \\
\midrule
Active site in top 5\%  & 97.1\% \\
Active site in top 10\% & 99.1\% \\
Direct hit (exact residue) & 6.7\%  \\
\midrule
100\% top-5\% ranking (EC classes) & 24 / 37  \\
\bottomrule
\end{tabular}
\end{table}

\section{Causal Ablation: SAE Features Causally Mediate ESM-2's Computation
         at Active Sites}
\label{sec:causal}

Section~\ref{sec:bio_validation} shows that SAE discriminative features correlate with active-site positions, but this does not establish causality. To test whether they actively influence ESM-2's computation, we intervene on the model's forward pass by modifying the activation of selected SAE features at specific residues and measuring the resulting change in ESM-2's downstream predictions.

\textbf{Intervention:}
We intercept the Layer~5 activation $\mathbf{h}^{(5)}$ and remove the
contribution of an ablation set $\mathcal{F} \subseteq \{1,\dots,D\}$
of SAE features directly in the residual stream.

\textbf{Measurement:}
For each position $p$ in a sequence of length $L$, we replace the
residue at $p$ with \texttt{[MASK]} and measure the change in
log-probability of the true amino acid $y_p^\star$ under the MLM head:
\begin{equation}
    \Delta_p(\mathcal{F}) =
        \log P^{\mathcal{F}}\!\left(y_p^\star \mid \mathbf{s}^{\text{mask}(p)}\right)
        - \log P^{\text{base}}\!\left(y_p^\star \mid \mathbf{s}^{\text{mask}(p)}\right),
    \label{eq:delta-p}
\end{equation}
where $\mathbf{s}^{\text{mask}(p)}$ denotes the input sequence with
position $p$ masked, $P^{\text{base}}$ is ESM-2's native output
distribution, and $P^{\mathcal{F}}$ is the distribution obtained after
applying intervention at Layer~5. 

We use a $2\times2$ design crossing \textbf{feature type} (EC-matched vs. count-matched random non-EC) with \textbf{position type} (active site vs. random background). We test: (T1) EC ablation at active sites vs. random positions within the same protein, (T2) EC vs. random feature ablation at active sites, and (T3) the feature$\times$position interaction, which controls for either main effect. We evaluate 2{,}000 GRIMM \citep{babjac2026grimm} training proteins from 22 EC classes with at least one EC-matched feature and one UniProt active-site annotation, scoring all active sites and 10 random background positions per protein.

\subsection{Results}
\label{sec:causal_results}
 
Table~\ref{tab:causal_2x2}, reports mean $\Delta_p$ values under all four
conditions across the 2,000 evaluated proteins. All three causal tests are
statistically significant.

\begin{table}[h]
\centering
\begin{minipage}[t]{0.55\textwidth}
    \centering
    \small
    \caption{Mean log-probability change ($\Delta_p$) across four
             ablation scenarios.}
    \label{tab:causal_2x2}
    \setlength{\tabcolsep}{8pt}
    \renewcommand{\arraystretch}{1.15}
    \begin{tabular}{@{}lcc@{}}
    \toprule
    \diagbox[width=2.2cm, height=0.9cm, innerleftsep=2pt, innerrightsep=2pt]%
        {Features}{Positions}
        & \textbf{Active site} & \textbf{Random} \\
    \midrule
    EC-matched & $-0.054 \pm 0.245$ & $-0.031 \pm 0.077$ \\
    Random     & $+0.004 \pm 0.182$ & $-0.015 \pm 0.062$ \\
    \bottomrule
    \end{tabular}
\end{minipage}
\hfill
\begin{minipage}[t]{0.43\textwidth}
    \centering
    \small
    \caption{Causal ablation statistical tests. Paired $t$-tests,
             $n = 2{,}000$ proteins; all significant at $\alpha = 0.05$.}
    \label{tab:causal_tests}
    \setlength{\tabcolsep}{6pt}
    \renewcommand{\arraystretch}{1.15}
    \begin{tabular}{@{}lccc@{}}
    \toprule
    \textbf{Test} & \boldmath$\Delta$ & \boldmath$t$ & \boldmath$p$ \\
    \midrule
    T1 & $-0.023$ & $-4.155$  & $3.4 \times 10^{-5}$   \\
    T2 & $-0.058$ & $-13.529$ & $5.7 \times 10^{-40}$  \\
    T3 & $-0.042$ & $-9.811$  & $3.2 \times 10^{-22}$  \\
    \bottomrule
    \end{tabular}
\end{minipage}
\end{table}

\textbf{Test 1:}
Ablating EC-matched features reduces log-probability more at active sites ($\Delta=-0.054$) than at random background residues ($\Delta=-0.031$), a difference of $-0.023$ (paired $t$-test: $t=-4.155$, $p=3.40\times10^{-5}$). Thus, the ablation effect is concentrated at functionally annotated positions rather than uniformly across the sequence.

\textbf{Test 2:}
At active sites, ablating EC-matched features causes a larger log-probability drop ($\Delta=-0.054$) than ablating the same number of random non-EC features ($\Delta=+0.004$). The $-0.058$ difference measures the additional loss caused specifically by EC-matched feature removal (paired $t$-test: $t=-13.529$, $p=5.74\times10^{-40}$), showing that the effect is feature-specific rather than a generic consequence of ablation.

\textbf{Test 3:}
The interaction between feature type and position type is:
\begin{equation}
    \underbrace{(\Delta_\text{EC,active} - \Delta_\text{EC,random})}_{\text{EC positional specificity}}
    -
    \underbrace{(\Delta_\text{rand,active} - \Delta_\text{rand,random})}_{\text{random positional specificity}}
    = -0.042
\end{equation}

The interaction is significant ($t=-9.811$, $p=3.17\times10^{-22}$), confirming a double dissociation: EC-matched features selectively affect catalytic residues, whereas random features show no positional preference. This rules out both general EC-feature effects and generic sensitivity of active sites to perturbation.

\subsection{Per-EC Class Analysis}
\label{sec:causal_per_ec}

\begin{table}[h]
\centering
\caption{Per-EC-class causal ablation results at 100\% feature ablation}
\label{tab:causal_per_ec}
\small
\begin{tabular}{lrrrrrr}
\toprule
\textbf{EC class} & \textbf{N} & \textbf{Feats} &
\textbf{EC$\rightarrow$Active} & \textbf{EC$\rightarrow$Random} &
\textbf{Random$\rightarrow$Active} & \textbf{Interaction} \\
\midrule
4.2.1.59  & 165 &   5 & $+$0.0502 & $+$0.0063 & $+$0.0338 & $+$0.0194 \\
6.3.5.7   & 141 & 225 & $-$0.0757 & $-$0.0874 & $-$0.0057 & $+$0.0134 \\
2.7.1.23  & 121 &  13 & $-$0.0143 & $-$0.0310 & $-$0.0166 & $+$0.0071 \\
\bottomrule
\end{tabular}
\end{table}

Table~\ref{tab:causal_per_ec} reports the three most frequently evaluated EC classes, ranked by interaction effect, our clearest measure of causal specificity. Large positive interactions (e.g., 4.2.1.59, 6.3.5.7, 2.7.1.23) show strong double dissociation, while near-zero effects may reflect incomplete UniProt annotations rather than SAE failure. Results for the top 15 classes are in Table~\ref{tab:causal_per_ec_full}.



\subsection{Baseline Comparisons}
\label{sec:baselines}

To test whether the causal effect is SAE-specific, we compare EC-feature ablation with three matched-magnitude baselines: random non-discriminative SAE features, random orthonormal directions, and top-$k$ PCA components ranked by ANOVA $F$-statistic against EC~L4 labels. For each protein, $k$ matches the number of EC-discriminative features, ensuring equal perturbation magnitude. SAE EC ablation produces the strongest active-site effect ($-0.023$; Table~\ref{tab:baseline_comparison}), while random-feature and random-direction baselines are null and PCA is weaker ($-0.0075$). Thus, the SAE effect is about $3\times$ larger than PCA, indicating that although active-site information is partly captured by dense directions, the SAE isolates it more cleanly while providing per-class, per-residue feature attribution.

\begin{table}[h]
\centering
\small
\caption{Method comparison at matched perturbation magnitude}
\label{tab:baseline_comparison}
\begin{tabular}{lc}
\toprule
Method  & T1~diff.\ $=\Delta_{\mathrm{active}}-\Delta_{\mathrm{random}}$.  \\
\midrule
\textbf{SAE EC features}   & $\mathbf{-0.023}$ \\
SAE random features        & $+0.0001$ \\
Random directions          & $-0.0007$ \\
PCA class-discriminative   & $-0.0075$ \\
\bottomrule
\end{tabular}
\end{table}



\section{Conclusion}

We presented a unified framework combining representation analysis, sparse feature decomposition, and causal intervention to study how protein language models internally encode enzymatic function. Three findings tie the work together. First, functional information in ESM-2 is most linearly accessible at an intermediate layer (Layer~5 of~6), not at the final layer closest to the pretraining objective. Second, a TopK sparse autoencoder trained on these representations recovers 1{,}865 discriminative features that (i)~align with specific EC Level~4 classes and (ii)~localise to annotated active site residues, ranking catalytic positions in the top~5\% of activations for 97.1\% of protein-feature pairs. Third, ablating these features inside ESM-2's forward pass selectively degrades its predictions at active sites, with a full double dissociation against both random features and random positions establishing that the features are not merely correlated with function but causally operative in the model's computation. More broadly, these results argue that layer selection is a first-order design choice rather than a technical detail, and that sparse feature dictionaries can serve as an interface between distributed PLM representations and mechanistic interventions. Extending this framework to larger PLMs is a natural next step. The per-class heterogeneity in causal effects we observe also raises a targeted question for future work: whether SAE feature quality degrades systematically for poorly-predicted enzyme classes, and whether such a diagnostic could guide improvements in function prediction for the long tail of underrepresented enzymes.

\bibliographystyle{unsrtnat}  

\bibliography{main}

\newpage
\appendix

\section{Discussion}

Our results challenge the default practice of using final-layer PLM embeddings for downstream tasks. Layer~5 outperforms both earlier and final layers across all EC hierarchy levels (Table~\ref{tab:layer_probe}); the final layer's degraded linear separability, despite its proximity to the MLM objective, mirrors observations in language models \citep{tenney2019bert, vig2020bertology} and extends similar findings in protein models for kinase classification \citep{kumar2025kinase} and EC prediction \citep{shi2023hdmlf}. That this pattern holds even in a 6-layer model suggests it reflects a general property of masked language model training dynamics rather than an artifact of network depth.

Sparse decomposition of Layer~5 recovers 1{,}865 discriminative features covering 131 EC Level~4 classes, consistent with the superposition hypothesis \citep{elhage2022toy}. These features localise to biochemically meaningful regions: active site residues rank in the top 5\% of activations for 97.1\% of protein-feature pairs (Table~\ref{tab:active_site_ranking}). The modest direct-hit rate (6.7\%) indicates that features encode active site neighbourhoods rather than individual residue identities, consistent with the classical view that enzymatic function is mediated by catalytic residues and their structural context. Notably, this spatial signal emerges from sequence alone, complementing prior work on implicit structure recovery in PLMs \citep{rao2020transformer}.

These results connect to a growing body of work applying SAEs to protein language models. {InterPLM} \citep{simon2024interplm} identified features corresponding to binding sites and structural motifs across 143 biological concepts; Adams et al.\ \citep{adams2025mechbio} showed that family-specific features concentrate in middle layers of ESM-2 (650M) and that SAE-based linear probes outperform raw-embedding probes for thermostability and localization tasks; Gujral et al.\ \citep{gujral2025pnas} demonstrated tight alignment between SAE features and Gene Ontology terms. Our findings are consistent with these studies: EC-discriminative features emerge in middle layers and provide more targeted signal than dense alternatives (Table~\ref{tab:baseline_comparison}, SAE effect 3$\times$ larger than PCA at matched perturbation magnitude). 

Where this work departs from prior studies is in establishing a causal link. Causal ablation shows these features are not passive correlates: removing EC-matched features selectively degrades ESM-2's predictions at annotated active sites (Tables~\ref{tab:causal_2x2}--\ref{tab:causal_tests}), with a significant interaction effect ruling out both feature- and position-specificity main effects as alternatives. Probing establishes that functional information is decodable \citep{simon2024interplm}; causal intervention establishes that it is used.

The per-EC heterogeneity in causal effects (Table~\ref{tab:causal_per_ec}) is notable. Classes such as EC~4.2.1.59 and EC~6.3.5.7 show clean double dissociations, while others show near-zero or inconsistent interaction effects. This may reflect genuine variation in how well ESM-2 represents different enzyme families, an observation consistent with evidence that current models perform poorly on rare or structurally diverse EC classes \citep{capela2025comparative}. Understanding whether SAE feature quality degrades systematically for poorly-predicted classes is a natural next step that could connect mechanistic interpretability to practical improvements in function prediction."

The enrichment analysis (Section~\ref{sec:enrichment}) shows that 26.3\% of proteins exhibit enrichment scores above 1.0 for EC-matched discriminative features at active sites. This majority-negative rate reflects the stringency of the metric, which requires the mean activation across all EC-matched features to exceed the background mean within the same protein. Many discriminative features fire specifically on subsets of their EC class (e.g., particular subfamilies or structural variants), producing high activation at active sites for some proteins but not others. The ranking analysis (97.1\% top-5\%) provides a more sensitive per-feature measure and is the appropriate metric for evaluating localization.


\textbf{Limitations.} Our experiments use ESM-2 (8M), the smallest model variant. \citep{adams2025mechbio} showed that SAE feature interpretability improves with model scale on ESM-2 (650M); whether the causal effects we identify strengthen, weaken, or qualitatively change at larger scale is an open question that we leave to future work. SAE features are not identifiable in a strict sense, and alternative decompositions may yield different bases. Feature sparsity and specificity are shaped by the long-tailed EC distribution, so learned structure is partially data-dependent. Annotation noise \citep{Schnoes} introduces uncertainty in causal attribution and explains part of the per-class heterogeneity in interaction effects (Table~\ref{tab:causal_per_ec}). We validate on active sites only and do not test binding sites, allosteric sites, or post-translational modification sites. We analyze a single layer; cross-layer feature interactions remain unexplored. Finally, we do not test whether the causal effect reflects genuine encoding of catalytic geometry versus sequence conservation patterns that correlate with active sites. Because active sites are often evolutionarily conserved, the observed effects may reflect conservation patterns, structural constraints, or catalytic function itself. Distinguishing among these possibilities requires additional conservation-controlled analyses that we leave to future work.

\section{SAE Training Details}
\label{app:sae_training}

\subsection*{Training Configuration}

Table~\ref{tab:sae_training_details} summarizes all SAE training hyperparameters.

\begin{table}[h]
\centering
\caption{SAE training hyperparameters and data configuration.}
\label{tab:sae_training_details}
\begin{tabular}{ll}
\toprule
\textbf{Setting} & \textbf{Value} \\
\midrule
\multicolumn{2}{l}{\textit{Data}} \\
Source model            & ESM-2 8M (\texttt{facebook/esm2\_t6\_8M\_UR50D}) \\
Layer                   & Layer 5 (optimal by linear probing) \\
Input dimension $d$     & 320 \\
Total residues          & 46,216,455 \\
Training residues (90\%)& 41,594,809 \\
Evaluation residues (10\%)& 4,621,646 \\
Corpus size on disk     & $\approx$59 GB \\
\midrule
\multicolumn{2}{l}{\textit{Optimization}} \\
Optimizer               & Adam \citep{kingma2014adam} \\
Learning rate           & $3 \times 10^{-4}$ \\
Batch size              & 4,096 residues \\
Epochs                  & 10 \\
Training objective      & MSE reconstruction loss (no L1) \\
Decoder normalization   & Unit-norm columns after every gradient step \\
\midrule
\multicolumn{2}{l}{\textit{Architecture sweep}} \\
Dictionary sizes $D$    & $\{4096,\ 8192,\ 16384,\ 32768,\ 65536\}$ \\
Sparsity levels $K$     & $\{64,\ 128,\ 256,\ 512\}$ \\
Total configurations    & 20 \\
\midrule
\multicolumn{2}{l}{\textit{Evaluation criteria}} \\
Primary metric          & Cosine similarity $\geq 0.97$ \\
Secondary metric        & MSE $< 0.30$ \\
\midrule
\multicolumn{2}{l}{\textit{Selected configuration}} \\
Dictionary size $D$     & 65,536 \\
Sparsity $K$            & 128 \\
Expansion factor        & $204\times$ \\
Cosine similarity       & 0.9908 \\
MSE                     & 0.1149 \\
Dead feature rate       & 63.6\% \\
\bottomrule
\end{tabular}
\end{table}
\newpage
\subsection*{Configuration Sweep Results}

Table~\ref{tab:sae_sweep_full} reports reconstruction quality metrics for
all 20 configurations. Configurations failing either pass criterion are
marked \xmark; passing configurations are marked \cmark. The selected
configuration ($D = 65536$, $K = 128$) is marked with $\dagger$.

\begin{table}[h]
\centering
\caption{Full SAE configuration sweep. Pass criteria: Cos $\geq 0.97$
         \textbf{and} MSE $< 0.30$.
         $\dagger$~Selected configuration.}
\label{tab:sae_sweep_full}
\small
\begin{tabular}{ccrrrrr}
\toprule
$D$ & $K$ & \textbf{Sparsity} & \textbf{Cos} &
\textbf{MSE} & \textbf{Dead\%} & \textbf{Pass} \\
\midrule
4096  &  64 & 1.6\% & 0.9699 & 0.3796 &  7.1\% & \xmark \\
4096  & 128 & 3.1\% & 0.9827 & 0.2234 &  1.3\% & \cmark \\
4096  & 256 & 6.2\% & 0.9966 & 0.0449 &  1.8\% & \cmark \\
4096  & 512 &12.5\% & 1.0000 & 0.0007 &  0.5\% & \cmark \\
\midrule
8192  &  64 & 0.8\% & 0.9721 & 0.3497 & 13.1\% & \xmark \\
8192  & 128 & 1.6\% & 0.9835 & 0.2116 &  3.8\% & \cmark \\
8192  & 256 & 3.1\% & 0.9967 & 0.0437 &  4.9\% & \cmark \\
8192  & 512 & 6.2\% & 0.9999 & 0.0011 &  1.6\% & \cmark \\
\midrule
16384 &  64 & 0.4\% & 0.9739 & 0.3266 & 21.0\% & \xmark \\
16384 & 128 & 0.8\% & 0.9840 & 0.2043 &  7.6\% & \cmark \\
16384 & 256 & 1.6\% & 0.9967 & 0.0444 & 10.7\% & \cmark \\
16384 & 512 & 3.1\% & 0.9999 & 0.0014 &  3.1\% & \cmark \\
\midrule
32768 &  64 & 0.2\% & 0.9750 & 0.3128 & 30.7\% & \xmark \\
32768 & 128 & 0.4\% & 0.9845 & 0.1980 & 14.9\% & \cmark \\
32768 & 256 & 0.8\% & 0.9968 & 0.0422 & 18.5\% & \cmark \\
32768 & 512 & 1.6\% & 0.9999 & 0.0022 &  5.3\% & \cmark \\
\midrule
65536 &  64 & 0.1\% & 0.9757 & 0.3034 & 42.8\% & \xmark \\
\textbf{65536}$^\dagger$ & \textbf{128} & \textbf{0.2\%} &
\textbf{0.9908} & \textbf{0.1149} & \textbf{63.6\%} & \cmark \\
65536 & 256 & 0.4\% & 0.9967 & 0.0445 & 27.8\% & \cmark \\
65536 & 512 & 0.8\% & 0.9998 & 0.0036 & 11.6\% & \cmark \\
\bottomrule
\end{tabular}
\end{table}

\begin{table}[h]
\centering
\caption{Per-EC-class causal ablation results at 100\% feature ablation}
\label{tab:causal_per_ec_full}
\small
\begin{tabular}{lrrrrrr}
\toprule
\textbf{EC class} & \textbf{N} & \textbf{Feats} &
\textbf{EC$\rightarrow$Active} & \textbf{EC$\rightarrow$Random} &
\textbf{Random$\rightarrow$Active} & \textbf{Interaction} \\
\midrule
4.2.1.59  & 165 &   5 & $+$0.0502 & $+$0.0063 & $+$0.0338 & $+$0.0194 \\
6.3.5.7   & 141 & 225 & $-$0.0757 & $-$0.0874 & $-$0.0057 & $+$0.0134 \\
2.7.1.23  & 121 &  13 & $-$0.0143 & $-$0.0310 & $-$0.0166 & $+$0.0071 \\
4.1.1.65  & 127 &   7 & $+$0.0018 & $-$0.0030 & $-$0.0028 & $+$0.0051 \\
3.4.21.89 &  34 &   5 & $+$0.0089 & $-$0.0170 & $+$0.0091 & $+$0.0043 \\
5.4.2.11  & 111 &  10 & $-$0.0046 & $-$0.0349 & $-$0.0038 & $+$0.0041 \\
5.4.2.10  & 169 &   8 & $-$0.0211 & $-$0.0093 & $-$0.0248 & $+$0.0036 \\
3.4.23.36 & 102 &   6 & $-$0.0128 & $-$0.0284 & $-$0.0050 & $+$0.0026 \\
3.1.3.16  &  78 &  17 & $-$0.0235 & $-$0.0132 & $-$0.0236 & $+$0.0000 \\
3.1.26.11 &  74 &  10 & $-$0.0268 & $-$0.0263 & $-$0.0258 & $-$0.0002 \\
2.7.13.3  &   1 & 155 & $-$0.1934 & $-$0.0212 & $-$0.1919 & $-$0.0004 \\
5.1.1.1   & 101 &   6 & $-$0.0351 & $-$0.0428 & $-$0.0252 & $-$0.0026 \\
3.1.13.4  &   1 &   5 & $-$0.1532 & $-$0.0164 & $-$0.1492 & $-$0.0058 \\
3.4.21.88 & 119 &  18 & $-$0.0053 & $-$0.0104 & $+$0.0015 & $-$0.0066 \\
\bottomrule
\end{tabular}
\end{table}


\newpage

\end{document}